\documentclass[10pt,twocolumn,letterpaper]{article}

\usepackage[preprint]{cvpr}      % To produce the REVIEW version
\usepackage{cuted} %< for strip environment

\usepackage{currfile} %< for \currfilebase macro

\usepackage{caption} %< for "\captionof" commands (teaser)
\usepackage{xspace}
\newcommand{\method}{\mbox{Ours}\xspace} %< table label for our pipeline (no system name in the paper)
\definecolor{sdEvent}{HTML}{CC3311} % class: Event clip and class (fall; staff touches a sterile surface; forklift gap < 0.5 m): tile frames, chips, curves, marks on frames
\definecolor{sdLookalike}{HTML}{33BBEE} % class: Look-alike clip and class (sit/kneel/squat; sideways miss 20-30 cm; pass >= 1.0 m): same uses as sdEvent
\definecolor{sdInk}{HTML}{222222} % neutral: Text, arrows, box outlines; also the frame of every REAL input (RGB start frame, real test video)
\definecolor{sdGenerated}{HTML}{DDAA33} % real-vs-generated: Frame of every GENERATED output clip or frame (photoreal render; baselines' generated video); strong colour of the photoreal stage
\definecolor{sdCG}{HTML}{332288} % stage-strong: Frame of CG render tiles (Blender mannequin driver, warehouse 2.5D layer before compositing)
\definecolor{sdGeo}{HTML}{66BB88} % stage-strong: 3D reconstruction and measurement marks: masks, floor plane, body skeleton, measured distance or onset, on 3D panels
\definecolor{sdOurs}{HTML}{367DBD} % plot: Ours (StuntDouble, A1) in plots and tables; equals cvprblue rgb(0.21,0.49,0.74) on purpose
\definecolor{sdOursTint}{HTML}{B7D3EC} % plot: Fill for our variants or ablations (A2-A4) and an 'ours' table-row highlight; always with sdOurs outline or hatch
\definecolor{sdBaseA}{HTML}{4D4D4D} % plot: Baseline 1 in plots (suggested E1 OmniFall synthetic set); pair with its own marker
\definecolor{sdBaseB}{HTML}{8C8C8C} % plot: Baseline 2 in plots (suggested E2 direct image-to-video diffusion); own marker
\definecolor{sdBaseC}{HTML}{B3B3B3} % plot: Baseline 3 in plots (suggested E3 VIGA); own marker
\definecolor{sdBaseD}{HTML}{D4D4D4} % plot: Baseline 4 in plots (suggested E4 GenHSI-style); bars need an sdInk outline
\definecolor{sdGrid}{HTML}{DDDDDD} % neutral: Grid lines, dividers, light rules
\definecolor{sdPaper}{HTML}{F7F7F7} % neutral: Panel background behind groups of boxes
\definecolor{sdStageInput}{HTML}{EDEDED} % stage-tint: Box fill: RGB input stage (start frame + event sentence)
\definecolor{sdStagePlan}{HTML}{F2DCEB} % stage-tint: Box fill: the agent's text plan (Opus: who is who, event and look-alike plan, repair)
\definecolor{sdStageGeo}{HTML}{D6EDD8} % stage-tint: Box fill: 3D reconstruction and code measurement (MoGe-2, masks, GEM-X, Kimodo, label rule)
\definecolor{sdStageCG}{HTML}{DCDAF0} % stage-tint: Box fill: CG render (Blender)
\definecolor{sdStagePhoto}{HTML}{F9E6B8} % stage-tint: Box fill: photoreal render (SCAIL-2; warehouse 2.5D layer + SCAIL-2 worker)
\definecolor{sdFalls}{HTML}{F3D9CC} % domain-tint: Chip fill behind the word 'falls' (never the only domain cue)
\definecolor{sdOR}{HTML}{D3ECEC} % domain-tint: Chip fill behind 'operating room' (never the only domain cue)
\definecolor{sdWarehouse}{HTML}{ECE6C4} % domain-tint: Chip fill behind 'warehouse' (never the only domain cue)
\colorlet{sdReal}{sdInk} % alias: real-input frames are drawn in ink
\usepackage{algorithm} %< alg:agent float (Sec. 3)
\usepackage[noend]{algpseudocode} %< alg:agent body

\definecolor{cvprblue}{rgb}{0.21,0.49,0.74}
\usepackage[pagebackref,breaklinks,colorlinks,allcolors=cvprblue]{hyperref}

\def\paperID{*****} % *** Enter the Paper ID here
\def\confName{CVPR}
\def\confYear{2027}

\title{Fine-grained Safety-Critical Event Generation via a Vision-as-Inverse Graphics pipeline with Verifiable Feedback}

\newcommand{\aff}[1]{\textsuperscript{\normalfont #1}}

\author{%
  Raahim Arbaz\aff{1}\hspace{0.7em}%
  Walid Khalid\aff{1,2}\hspace{0.7em}%
  Muhammad Ibrahim Khalid\aff{1,3}\hspace{0.7em}%
  Daneyal Rafique\aff{1}\hspace{0.7em}%
  Irtaza Khalid\aff{1}\\[6pt]
  \normalsize
  \aff{1}Gray Scrubs AI\qquad
  \aff{2}Lahore University of Management Sciences\\
  \normalsize
  \aff{3}The Hong Kong University of Science and Technology\\[4pt]
  \small\texttt{\{raahim,waleed,ibrahim,daneyal,irtaza\}@grayscrubsai.com}
}

\begin{document}
\twocolumn[{%
\renewcommand\twocolumn[1][]{#1}%
\maketitle
% Page-1 teaser: what goes in (one start frame, two sentences) and what comes out (event and look-alike clip, each with its 3D-measured label), per domain.
% Not a float: it is typeset in the title block, so main.tex needs
%   \twocolumn[{\renewcommand\twocolumn[1][]{#1}\maketitle\input{fig/teaser_p1}}]
% in place of \maketitle (preamble.tex already loads caption for \captionof).
% Source: paper-verbose/img/teaser_p1/ (src/fig_teaser.py, assets/, MANIFEST.tsv, REVIEW-LOG.md). Style rules: research/handoffs/TEASER-STYLE.md.
\begin{center}
  \centering
  \captionsetup{type=figure}
  \includegraphics[width=\textwidth]{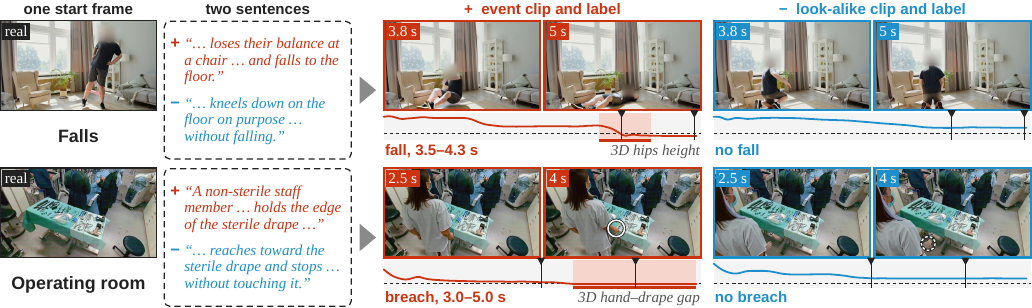}
  \captionof{figure}{\textbf{From one start frame and two sentences, our agent makes an event clip and a look-alike clip and, with a check it wrote as code, labels both and times the event in 3D.} Rows: a falls run~\cite{pexels} and an operating-room run~\cite{ozsoy2025mmor} whose non-sterile person the agent added from a shared reference image. Strips: one check quantity, threshold dashed, labelled event shaded, markers at the frames shown. Ring: hand on drape; dashed: stopped short, person partly out of frame. Runs hand-picked, not typical; tiles cropped, falls faces blurred.}
  \label{fig:teaser}
\end{center}%

}]
% Method overview: the pipeline band of the main figure alone (the clip rows moved to the page-1 teaser, fig/teaser_p1.tex).
% Source: paper-verbose/img/mainfig/ (src/fig_pipe.py = copy of src/fig_v2.py without the clip rows; MANIFEST.tsv, src/REVIEW-LOG.md).
\begin{figure*}[t]
  \centering
  \includegraphics[width=0.8\textwidth]{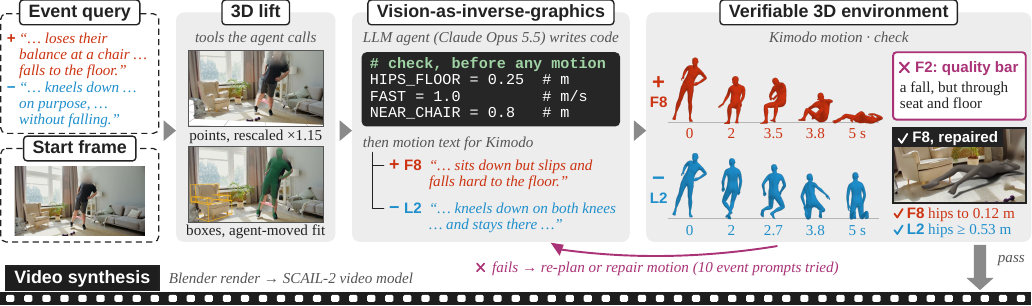}
  \caption{\textbf{Our pipeline on the falls run of \cref{fig:teaser}.} The agent lifts the start frame~\cite{pexels} to 3D, writes its check as code, and edits motion until event F8 and look-alike L2 pass; F2, a fall, fails the quality bar (motion not shown). F8: plain render. Tiles cropped, faces blurred.}
  \label{fig:method}
\end{figure*}

\begin{abstract}

Deployment of physical AI in settings like autonomous driving, warehouse automation and surgical robotics, face safety-critical scenarios that manifest in the long-tail and are rarely encountered, yet incredibly costly when they occur. Synthesizing such rare, out-of-distribution data is one way to mitigate failure modes that arise when models meet them. Towards that end, we present a novel rare-event synthesis technique that preserves fine-grained features via a novel 2D-to-3D video generation pipeline, reconstructing scene geometry and key features in a domain-agnostic manner. Further, building on recent advances in fine-grained segmentation and Vision-as-Inverse-Graphics (VIG) via coding agents with verifiable feedback as code and physics engine simulations, we construct realistic, controllable rare events that match or outperform state-of-the-art baselines including zero-shot/fine-tuned text-to video diffusion and vanilla VIG approaches at qualitative macro (e.g. FVD) and micro-level (e.g. DINOv3 patch-MMD) visual metrics whilst retaining realism in terms of physics constraint violations and outperforming downstream classifiers trained on these synthetic data.

\end{abstract}

\section{Introduction}
\label{sec:intro}
Safety-critical event synthesis is an important problem to address long-tail scenarios encountered in the deployment of autonomous, actionable physical AI systems in the real world not only with respect to their safe and efficient evaluation~\citep{bergamini2021simnet, feng2022trafficgen, pronovost2023scenario, tan2021scenegen, chang2024safesim} but also for training purposes~\citep{schneider2026, hanselmann2022king}. Such long-tail scenarios are rare and classical data mining is infeasible for their provision. This is true commonly in settings involving autonomous driving~\citep{feng2022trafficgen} but also for robots in the factory~\citep{huck2022hazardousworker}, in operative-surgical settings~\citep{venkatesh2025missionbalance, sivakumar2025sg2vid} and, less commonly, in ambient-surgical settings~\citep{schneider2026}.

Generating a safety-critical rare event $E$ amounts to sampling the scene data probability distribution $P(\cdot \mid E)$, where $P(E)\ll 1$. Rare-event simulators~\citep{lee2020ast,sinha2020nbs,dawson2025calnf} model likely failures or give calibrated estimates of $P(E)$, but they rely on task-specific densities over hand-built simulators that do not transfer zero-shot. Adversarial search~\citep{rempe2022strive,hanselmann2022king} and procedural synthesis~\citep{acsintoae2022ubnormal,duan2025aha} find failures cheaply but are uncalibrated, suffer from sim-to-real gaps and do not generalize across domains zero-shot. More recently, large pre-trained diffusion models~\citep{rombach2022ldm,blattmann2023svd} offer broad visual priors that are richly expressive in capturing the global data scene distribution due to the sheer size of the pre-training corpus, which can be steered toward $E$ through guidance~\citep{ho2022cfg,chung2023dps,xu2025diffscene} or adapted from a small dataset~\citep{schneider2026}. For the multi-modal and spatiotemporal domain, diffusion modeling including in-painting~\citep{lugmayr2022repaint} and generation~\citep{brooks2024video, gupta2024photorealistic} is a popular method to generate events, including human-object interaction based events~\citep{li2026genhsi} and safety-critical events~\citep{schneider2026}.

However, image and video diffusion models suffer from certain key limitations including tail fidelity, physical and causal plausibility, diversity and coverage of the rare domain, controllability and realism~\citep{song2019ncsn,kang2025physical, kynkaanniemi2024guidance}. Controllability is mostly handled via conditioning~\citep{controlnet2023} especially on trajectory-based keyframes~\citep{dragnuwa2023} since video diffusion modeling is prone to unrealistic, unwanted macro and fine-grained artifacts akin to hallucinations in Large Language Models (LLMs)~\citep{motamed2026generative}. For 3D interactions, a promising way to obtain realistic, fine-grained keyframes is via differentiable inverse graphics~\citep{liu2019softras}, recently involving 3D Gaussian based pose and affordance estimation and pixel-level optimization~\citep{li2026genhsi, li2024zerohsi}. However, its reliance on local gradients makes it brittle to overfitting on local minima especially when the initial frame is far from the target.

In this paper, we aim to motivate an alternative program-synthesis based approach to inverse graphics: Vision-as-Inverse-Graphics (VIG)~\citep{yin2026vision}, and adapt it for safety-critical event generation. It is known that Vision-Language Models (VLMs) can synthesize scene programs in one pass from broad semantic priors, but this process is heavily prone to artifacts and hallucinations when done in a one-shot, open-loop manner and without fine spatial grounding~\citep{sun20253d,yin2026vision}. Interleaving program synthesis with rendering and visual verification in a graphics engine closes this loop, combining both strengths~\citep{yin2026vision}, and can yield scenes that are compositional and editable. In this way, the advanced program synthesis ability of modern LLMs, which is a direct and further optimizable product of reinforcement learning with verifiable rewards~\citep{lambert2024tulu3, guo2025deepseekr1}, can be leveraged for more expressive, fine-grained scenes using feedback from the graphics engine (e.g. Blender) in an agentic code-based environment similar to the VIGA agent~\citep{yin2026vision}. However, VIGA neither measures an event label nor makes event and look-alike pairs. A clip generated from a prompt carries only that prompt's label, so whether and when the event happens must be checked afterwards. We argue that the label of a generated event should instead be ascertained in 3D, not just confined to being named in a prompt without validation.

Our key idea is to augment VIGA-style~\citep{yin2026vision} agent with tool calls to specialized computer vision foundation models e.g. for segmentation and tracking artifact generation and verifiable feedback from physics engines of the generated trajectories. We initialize VIGA with a with a single start frame (plus shared reference images) and ask it to write, before any motion, the code that measures this label in a metric 3D scene. The scene is built from the frame by segmentation, metric depth and, where used, fitted body meshes. People are moved by text-to-motion and physics simulation, objects by code. Since our goal is to demonstrate fine-grained realistic video generation, we consider the task of generating a target rare event and a closely related look-alike event. The agent must edit motion in 3D until an event clip and a look-alike clip, in which the event must not happen, both pass this check, and the clips are rendered through the frame's camera and made photorealistic (\cref{fig:teaser}).

We evaluate this approach for safety-critical event generation in multiple downstream domains, training a detector on each compared source for detecting human falls, detecting sterility breaches in the operating room and distinguishing between patting and pushing events, against VIGA, GenHSI-style and direct image-to-video diffusion in every domain, and also against OmniFall's synthetic set~\citep{schneider2025omnifall} for falls. Trained on its synthetic clips alone, our method's detector outperforms SoTA baselines on real falls, in the wild and indoors. For sterile breaches in real MM-OR videos \citep{ozsoy2025mmor}, the agent's clips give the highest AUROC, ahead of direct diffusion and comparable to simpler VIGA and GenHSI baselines. As a check beyond safety-critical events, on real pushes against pats in PKU-MMD~\citep{liu2017pkummd} the agent's detector again has the highest AUROC of the generated sources.

Our contributions are summarized as follows:
\begin{itemize}
\item A general agentic framework that generates safety-critical events from a start frame via Vision-as-Inverse-Graphics (VIG) program synthesis in a metric 3D scene, where the prompt asks the agent to write first the code that measures each label with physical constraint satisfaction via verifiable feedback from a physics engine and external vision foundation models for realistic augmentations during video generation.

\item We demonstrate that the same framework, with the photorealistic tools extended to two people, yield labelled clip pairs in 3 distinct domains: falls, ambient-surgical and a two-person push against a pat.
\end{itemize}

% Related work (2026-11-03): the author's ICLR related work (iclr2027_conference.tex lines 83-107) kept word for word where it still holds; grammar slips repaired.
% Citation fixes per ~/.cache/papersesh/CITATIONS-REPORT.md items 4, 9 and 10. Item 11 (ellipsoids, drag-based editor) checked in the schneider2026 full text: both are there. Item 9: GenHSI's full text has 3D Gaussians optimized by rendering and comparing.
% Duplicate cite keys merged (liu2019soft -> liu2019softras, li2026zerohsi -> li2024zerohsi).
\section{Related Work}
\label{sec:related}
\paragraph{Vision as inverse graphics.} Recovering a 3D programmatic scene from a 2D photograph originates from the Block Worlds thesis~\citep{roberts1963machine}, which fit projectively transformed 3D primitives to extracted edges to obtain a compositional model renderable from novel viewpoints. Subsequent work chiefly split into two paradigms. Differentiable inverse graphics methods~\citep{blanz1999morphable,loper2014opendr,liu2019softras}, which optimize continuous scene parameters through a renderer, offer fine-grained grounding but are prone to local minima, and constrain video generation in recent human-scene interaction methods~\citep{li2024zerohsi,li2026genhsi}. Alternatively, program-based approaches recover symbolic, editable scene descriptions~\citep{kulkarni2015picture}, and recently via LLM-generated graphics code~\citep{hu2024scenecraft,huang2024blenderalchemy}. VIGA~\citep{yin2026vision} unifies both through an iterative code-render-inspect loop, which we adopt to synthesize events with measured labels. However, VIGA only shows 4D dynamics qualitatively and does not measure an event label or does fine-grained synthetic generation of images/videos. Moreover, standard VIGA does not leverage physical simulators for verifiable feedback to improve physical realism of the agent's generations. Generative Human-Scene Interaction (GenHSI)~\citep{li2026genhsi} is a closely related technique belonging to the first paradigm. It pipelines LLM textual scene descriptions into 3D keyframes based on pose estimation and view-canonicalized 2D inpainting for generating interactions. A key limitation is that 3D physical constraints are imposed via differentiable distance-based losses and VLM reasoning on 3D keyframe poses lifted from 2D inpainting. A video model interpolates these, so nothing checks the motion in between, which can lead to artifacts, whereas our approach asks the agent to impose them natively via code unit tests on the 3D dynamics of the scene.

\paragraph{Safety-critical rare event synthesis.}
% IRTAZA-CHANGED 2026-11-10 by papersesh on Raahim's OK (#269): "across falls, warehouse and surgical settings" -> "across falls and surgical settings". Old file ~/.cache/papersesh/sec4-es/2_related.pre-whrm.tex
Most prior work in this space targets autonomous driving including adversarial optimization in learned traffic priors~\citep{rempe2022strive} or vehicle kinematics~\citep{hanselmann2022king} and guided diffusion over multi-agent trajectories~\citep{chang2024safesim, xu2025diffscene}. These methods operate on low-dimensional scene representations and model predominantly vehicle-vehicle interactions. In robotics, failure data is obtained either by scripted perturbation of successful demonstrations~\citep{duan2025aha} or by searching over hand-parametrized human models in simulation~\citep{huck2021adversarial, huck2022hazardousworker}; neither approach learns a generative model of the hazard itself. In surgery, generative models mainly rebalance rare classes~\citep{venkatesh2025missionbalance} or follow scene graphs~\citep{sivakumar2025sg2vid} in operative video. Ambient, room-level events such as sterile-field violations are addressed only by~\citet{schneider2026}, whose ellipsoid conditioning and drag-based editor lack fine-grained control over interactions. Safety-critical interactions involving humans remain largely unexplored outside driving. In contrast, we generate interaction-level rare events between people and objects with one agent asked to measure each label in a metric 3D scene, across falls and surgical settings.

\paragraph{3D conditioned video diffusion.}
Dense structure maps such as depth, edges and segmentation steer image and video diffusion~\citep{controlnet2023,videocomposer2023,cosmostransfer2025}, including unified and in-context LoRA formulations~\citep{vace2025,iclora2024}. Sparse controls such as trajectories~\citep{dragnuwa2023} or keyframes~\citep{sparsectrl2023} are easy to author but underconstrain fine-grained interactions which violate realism. Several methods therefore render a 3D representation into the control: parametric bodies~\citep{champ2024}, 3D tracks~\citep{das2025}, boxes and trajectories~\citep{cinemaster2025,trajmaster2024,magicdrive2024}, or coarse geometry and 3D caches~\citep{i2v3d2025,gen3c2025}. Likewise, Real2Edit2Real edits reconstructed robot scenes~\citep{real2edit2real2025}. We also author in 3D, but reconstruct the scene from a single frame, edit it with fitted body meshes via a language-guided agent~\citep{yin2026vision}, and render through the frame's camera into a plain video that an existing image-to-video model makes photoreal, with the label required from the 3D scene rather than the pixels. Note that our framework is orthogonal to diffusion, vision and language modeling and benefits directly from future improvements in these.

\section{Method}
\label{sec:method}
% What each tool the agent called produced in 3D, one run per domain (those of the main figure).
% Source: paper-verbose/img/method3d/ (src/tiles.py, src/fig_nowh.py, assets/rows_*.tsv).
\begin{figure*}[t]
  \centering
  \includegraphics[width=\textwidth]{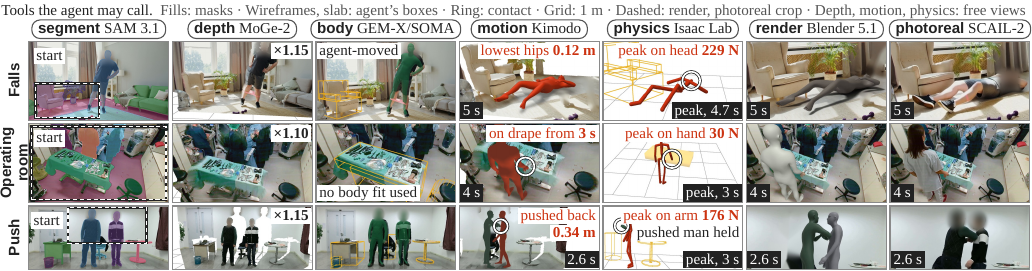}
  % caption shortened to CVPR norm (Raahim #285); long version in ~/.cache/papersesh/captions-1110/bak/
  \caption{\textbf{What our agent's tools returned and what its check measured (red), on one event clip per domain.} Falls, operating room: the hand-picked runs of \cref{fig:teaser}, operating-room person added; push: the start of \cref{fig:qualcomp}, picked by hash. Metres: MoGe-2's estimate $\times$ the agent's rescale. White: no points; smears: inpainted background; mannequin shades: each run's own; falls, push faces blurred.}
  \label{fig:method3d}
\end{figure*}

\paragraph{Problem setup.} Given a start frame $I$ from a fixed camera with projection $\Pi:\mathbb{R}^3 \to \mathbb{R}^2$ and two sentences, an event $E$ that must happen and a look-alike that should resemble it but in which $E$ must not happen, we aim to generate an event clip and a look-alike clip $x_{1:T}$ of 3 to 8 seconds that start from $I$, keep its camera and carry a label measured in 3D. Symbolically, the pipeline for one clip (\cref{fig:method}) is
\begin{equation}
I \xrightarrow{\ \mathrm{lift}\ } \mathcal{S} \xrightarrow{\ q(\cdot \mid e,\,\mathcal{S})\ } M \xrightarrow{\ R_{\Pi}\ } g \xrightarrow{\ p_{\theta}(\cdot \mid g,\,I)\ } x_{1:T}.
\label{eq:pipeline}
\end{equation}
Here $\mathcal{S}$ is a metric 3D scene lifted from the frame, $M$ the motion of its people and objects, drawn for a sentence $e$, $R_{\Pi}$ a renderer that draws scene and motion through the frame's camera into a plain video $g$, and $p_{\theta}$ a video diffusion model that turns $g$ into the photoreal clip. Note that the label is not read from the clip $x_{1:T}$ and is rather measured on $(\mathcal{S}, M)$ by a check, which we define below.

The main configuration of our pipeline is a single LLM agent, Claude Opus 5.5~\citep{anthropic2026opus55}, that runs autonomously on each start within the code-render-inspect loop of VIGA~\citep{yin2026vision}, which we extend to measured labels and paired clips. Note that \cref{eq:pipeline} is a dynamic program: inside a sandbox without internet access, the agent decides which fixed tools to call and when, and writes its own code. One prompt and one set of tools serve falls, operating-room sterility breaches and a two-person push against a pat, with no label rule or threshold written by hand for any; only the photoreal tool was extended, to bind two people in one pass. The sentences name the event, its setting where one is given and, in operating-room look-alikes, the distance. A folder of reference images of people and objects, shared by all starts, can supply someone or something the frame lacks, whilst the agent is never given the fixed-rule code, clips from other sources or the test data.

\paragraph{Measuring the event in 3D.} GenHSI~\citep{li2026genhsi} imposes physical constraints through distance-based losses and VLM reasoning on keyframes, whereas a prompted video diffusion model leaves them to the prompt alone. In contrast to both, we ask the agent to impose them natively via a code unit test on the 3D dynamics, which we call the check. Before generating any motion, the agent is asked to write code that reads its 3D scene $\mathcal{S}$ and the motions $M$ of a clip and returns
\begin{equation}
c(\mathcal{S}, M) = (y, t_{\mathrm{on}}, t_{\mathrm{off}}, \mathbf{m}),
\label{eq:check}
\end{equation}
where $y \in \{0, 1\}$ states whether $E$ happened, $t_{\mathrm{on}}$ and $t_{\mathrm{off}}$ are its onset and offset, and $\mathbf{m}$ holds the measured numbers. Typically, a check computes measurements $\mathbf{m}_t = f(\mathcal{S}, M_t)$ at every frame $t$, \eg heights above the floor, distances between bodies and objects, speeds or simulated contact forces, and sets $y = \mathbf{1}[\phi(\mathbf{m}_{1:T})]$ for a predicate $\phi$ over them, from which the onset and offset are read as well. Both $f$ and $\phi$ are the agent's own code: what to measure and, apart from a distance that a sentence names, where to set a threshold are left to the agent, which may use geometry, physics simulation or both. In this way, the $E$ of $P(\cdot \mid E)$ in \cref{sec:intro} becomes measurable as the condition $y=1$ in the agent's own scene. The prompt makes the check the only thing that decides a label and asks for it before any motion is generated, so that the event is defined first.

\paragraph{Metric 3D scene.} Such a test needs fine spatial grounding, so the agent builds a 3D scene at estimated metric scale from the frame (\cref{fig:method3d}). Each pixel $u$ is lifted to a 3D point $X(u) = s\,P(u)$, where $P$ is the metric point map of MoGe-2~\citep{wang2025moge}, which also estimates normals and the intrinsics of $\Pi$, and $s$ is a scale correction. Instances can be segmented with SAM 3.1, a later release of SAM 3~\citep{carion2025sam}, so that the lifted points can be grouped into floor, objects and people, and people can be fitted with GEM-X~\citep{nvidia2026gemx,li2025genmo} as SOMA body meshes~\citep{saito2026soma} with pose parameters $\theta$. The prompt asks for the floor, the relevant objects and people and the camera in one metric frame, which together form $\mathcal{S}$, but leaves their assembly, \eg a plane fitted to the floor points or simple solids for furniture, to the agent's own code. Since the scale of MoGe-2 is a network estimate rather than a calibration, the agent may choose $s \neq 1$ but must state its assumptions and how it checked them.

\paragraph{Motion synthesis.} People can be moved with Kimodo~\citep{rempe2026kimodo}, a motion diffusion model trained on motion capture that turns text and constraints into 3D motion on the SOMA skeleton, and objects with the agent's code. A motion is thus a sample $M = \theta_{1:T} \sim q(\cdot \mid e, \mathcal{S})$, conditioned on a text prompt that the agent writes for the sentence $e$ and on constraints read from $\mathcal{S}$, \eg a first pose fixed to the fitted pose of the photographed person, so that the clip starts from the frame, or root waypoints that place the action in the scene. Where contact and forces matter, rigid bodies can be simulated in PhysX through Isaac Lab~\citep{nvidia2025isaac}, optionally with a humanoid following $M$ as a reference via the general motion tracker of ProtoMotions~\citep{tessler2025protomotions,tessler2024maskedmimic}, and poses and contact forces are read back, so that $\mathbf{m}$ may hold simulated as well as geometric numbers.

\paragraph{Verifiable feedback.} The agent may draw several samples per clip and is asked to run the check on every attempt. Interleaving motion synthesis with this measurement closes the loop: with $y(M)$ the label that $c(\mathcal{S}, M)$ returns, the agent searches for an event motion $M^{+}$ and a look-alike motion $M^{-}$ such that
\begin{equation}
y(M^{+}) = 1, \quad y(M^{-}) = 0, \quad b(\mathcal{S}, M^{\pm}) = 1,
\label{eq:accept}
\end{equation}
where $b$ is a quality bar set by the prompt and measured by the agent's own code, since a label is of little use if the event cannot be seen or bodies intersect. The event or its absence must be visible from the frame's camera, nothing may pass into a body, an object or the floor, every part of every body is checked in the look-alike, and measurements that disagree must be settled by fixing the motion or giving the label they support. A failed measurement is treated as feedback for changing the plan, placement, timing, pose, motion or scene, but not the check, since a loop that may edit its own test could pass any clip by weakening it. However, an agent that finds the check itself wrong may fix it, provided it says what was wrong and reruns it on every earlier attempt. The loop ends with a pair, one clip or none, a clip being given up only with a statement of why no tool can fix it. Labels therefore need no person or external checker in the loop: they come from the agent's own check, and the sampled checks of \cref{sec:results} find that they largely hold.

\paragraph{Rendering and outputs.} Blender 5.1~\citep{blender51} draws the meshes of the chosen motions through the frame's pinhole camera over a background image, which gives the plain render $g = R_{\Pi}(\mathcal{S}, M)$. We instantiate $p_{\theta}$ as SCAIL-2~\citep{yan2026scail}, a fine-tuned Wan2.1~\citep{wanteam2025wan} image-to-video diffusion model, which turns each plain render into a photoreal video, taking appearance from the frame and any reference image used. The check reads the scene and motions rather than these videos, so a label states what happened in the agent's own 3D scene.

\section{Experiments}
\label{sec:experiments}
% fig:qualcomp is input here so that it tops the page before tab:results and their captions do not touch.
\begin{figure*}[t]
  \centering
  \includegraphics[width=\textwidth]{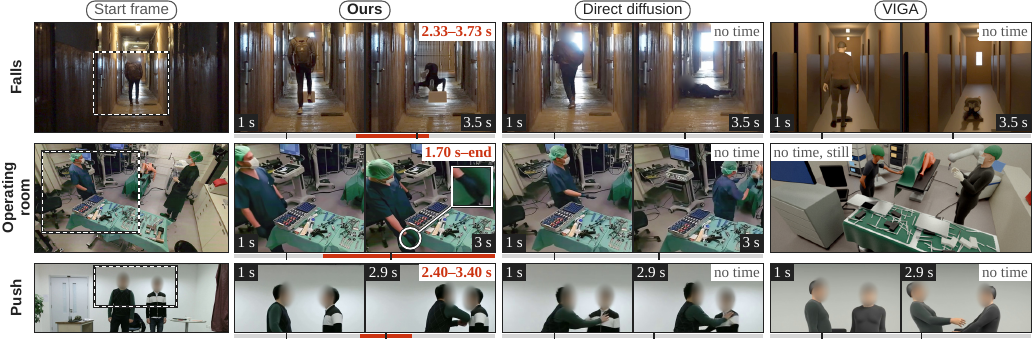}
  % caption shortened to CVPR norm (Raahim #285); long version in ~/.cache/papersesh/captions-1110/bak/
  \caption{\textbf{Of these, only ours states an event time from its own check (red).} Frames before and inside our window (bars: 0--5\,s, frames ticked; dashed: crop). Ring, inset: the timed breach. Falls box: agent-added. Starts picked by a hash of their ids; frame times after viewing (push: preset). VIGA's OR tile: a still its detector did not train on. Not shown: GenHSI-style, OF-Syn, fixed rules. Falls, push faces blurred; falls equally brightened.}
  \label{fig:qualcomp}
\end{figure*}

\subsection{Setup}
\label{sec:setup}

We judge each source by the detector it trains, as OmniFall~\citep{schneider2025omnifall} does for its synthetic falls. Our agent returned a check-labelled pair for 119 of 120 fall starts, 64 of 65 operating-room starts and all 25 push-against-pat starts (\cref{fig:qualcomp}), of which we keep the clips whose final label agrees with their sentence (input prompt).

% tab:setup (Table 1) removed 2026-11-17 on the PI's word ("table 1 is also useless"); verbatim copy ~/.cache/papersesh/bak_1117-1553/sec/4_experiments.tex. Clip counts moved into "Detectors and tests"; cost stays in Limitations.
\paragraph{Starts.} Falls start from Pexels~\citep{pexels} photos and video frames of rooms with a templated fall mechanism and a look-alike of sitting, kneeling or squatting. Operating-room starts are views from one camera of 12 development recordings of MM-OR~\citep{ozsoy2025mmor}, in which real surgeons operate on a knee model; the sentences ask for a hand that touches the instrument table, drape or operating table or misses it by about a forearm's length. As a check beyond safety-critical events, push-against-pat starts are 25 idle frames from 8 middle-camera recordings of PKU-MMD~\citep{liu2017pkummd}, two-person actions in one lab room; its sentences, a push that sends the other person back and a pat that leaves them in place, were worded with the dataset's test-side pushes and pats in view.

\paragraph{Baselines.} We compare our agent against four external sources: OmniFall's synthetic Wan2.2 clips (\emph{OF-Syn}), direct image-to-video diffusion with Wan2.2~\citep{wanteam2025wan}, VIGA~\citep{yin2026vision} and \emph{GenHSI-style}, our re-implementation of GenHSI~\citep{li2026genhsi}. VIGA sees three calibrated views in the operating room, where we use its first-attempt stills, each of which sits at the event, whereas in falls it sees only the start frame and makes clips. Note that VIGA here is our own variant rather than the published system: for clips, its planner has access to tools that generate people and their motion trajectories, and scripted checks of the rendered motion are fed back to it, which we intend as a stronger baseline than plain VIGA (supplement). We also report \emph{fixed rules}, our earlier configuration with the same models, in which fixed code places the motion and hand-set rules decide the label; with more input, no falls mechanism sentence and a pair kept only where an LLM reader agrees, it differs from the agent in several ways at once. In push against pat OF-Syn and fixed rules were not run, and GenHSI-style animates one person only, as published.

\paragraph{Detectors and tests.} Every test shares one design: a frozen backbone with a small head trained on one source alone, with 10 seeds and the same number of clips per source within a domain (234 on falls, 94 in the operating room and 50 in push against pat). Falls and push against pat use V-JEPA~2~\citep{assran2025vjepa2} ViT-L features of 16-frame windows, whereas the operating-room test, with 1 frame per second and VIGA's stills, uses DINOv3~\citep{simeoni2025dinov3} frame features. The falls tests score Fall or Fallen on OmniFall's in-the-wild videos and 220 staged indoor videos, with the same detector trained on 81 real videos and their timed labels as a reference. The push-against-pat test scores 64 real pushes against 63 real pats of people in no start, though in the starts' room and camera, with 16 real clips from the start recordings as the reference; one test person resembles a start-side person, and without that pair of recordings the agent's AUROC is unchanged. The operating-room test uses MM-OR recordings no source drew a start from. Its positives are the event every source was asked for, the wrong person touching a draped sterile surface, taken from MM-OR's sterile-breach labels where camera~05 shows the breach (rule: supplement). We score them within recording against all other frames and against \emph{near misses}, in which the same role comes close to the same surface without a breach. The 12 recordings our starts came from hold 0 breaches of the asked kinds, so they give no real training data for this test. AUROC is the measure these tests were built around; we also read the same heads as a decision, since with no real clip no cut-off can be set: \emph{balanced accuracy} is the mean share of real events and of non-events a head gets right at its own decision, within each recording in the operating room (rules: supplement).

% tab:results is placed here, on the page after fig:qualcomp, so that it tops the first results page.
\begin{table*}[t]
\centering
% caption shortened to CVPR norm (Raahim #285); long version in ~/.cache/papersesh/captions-1110/bak/
\caption{\textbf{Detectors trained on each source alone: AUROC (AUC$\uparrow$) and balanced accuracy (BA$\uparrow$, \%; OR: per recording).} Bold: highest generated source, and BA within 0.1 point of it. $\dagger$, $\ddagger$ (AUC only): clear lead over the best external baseline, over our fixed rules (\cref{sec:setup}). --: no real breaches.}
\label{tab:results}
\small
\setlength{\tabcolsep}{6pt}
\renewcommand{\arraystretch}{0.92}
\begin{tabular}{@{}lcccccccccc@{}}
\toprule
 & \multicolumn{4}{c}{Falls} & \multicolumn{4}{c}{OR breach} & \multicolumn{2}{c}{Push vs.\ pat} \\
\cmidrule(lr){2-5}\cmidrule(lr){6-9}\cmidrule(lr){10-11}
 & \multicolumn{2}{c}{In the wild} & \multicolumn{2}{c}{Indoor} & \multicolumn{2}{c}{vs all} & \multicolumn{2}{c}{vs near miss} & & \\
Source & AUC & BA & AUC & BA & AUC & BA & AUC & BA & AUC & BA \\
\midrule
GenHSI-style~\citep{li2026genhsi} & 0.687 & 64.0 & 0.823 & 76.3 & 0.525 & 52.3 & 0.499 & 51.1 & 0.753 & 65.1 \\
OF-Syn~\citep{schneider2025omnifall}, falls only & 0.759 & \textbf{67.6} & 0.789 & 70.5 & n/a & n/a & n/a & n/a & n/a & n/a \\
Direct diffusion~\citep{wanteam2025wan} & 0.662 & 55.3 & 0.749 & 60.0 & 0.556 & 52.0 & 0.438 & 49.7 & 0.946 & 67.7 \\
VIGA~\citep{yin2026vision} & 0.627 & 58.5 & 0.812 & 60.7 & 0.499 & 51.0 & 0.546 & 50.8 & 0.925 & 69.2 \\
\midrule
\method, fixed rules & 0.790 & 67.2 & 0.810 & 76.5 & 0.570 & 51.4 & 0.538 & 47.8 & n/a & n/a \\
\method, agent & \textbf{0.796}\rlap{$^{\dagger}$} & \textbf{67.7} & \textbf{0.894}\rlap{$^{\dagger\ddagger}$} & \textbf{79.1} & \textbf{0.630} & \textbf{55.2} & \textbf{0.666}\rlap{$^{\ddagger}$} & \textbf{55.5} & \textbf{0.955} & \textbf{85.6} \\
\midrule
Real only & 0.863 & 78.2 & 0.879 & 81.6 & -- & -- & -- & -- & 0.974 & 89.2 \\
\bottomrule
\end{tabular}
\end{table*}
% tab:quality (2026-11-17, PI: "one table. all datasets. all micro macro metrics", scores only, in the paper). Merges the supplement's tab:suppl-q-set (FVD, patch-MMD), tab:suppl-q-clip (DOVER, LPIPS, Dyn.) and tab:suppl-q-or (OR patch-MMD); OR FVD = x/ctrl/or/set/*_orig/fvd (equal N, no interval, carries no lead: freeze/N11-micro-violation.md reading rule). Bold = best value of a column, except OR P-MMD and OR FVD (checker 2026-11-17: the reading rule gives no lead there).
\begin{table*}[t]
\centering
\caption{\textbf{Clip quality on falls and the operating room: macro and micro measures.} \emph{Macro}: FVD against real video, DOVER and VBench dynamic degree (Dyn., share of clips with motion). \emph{Micro}: DINOv3 patch-MMD against real video (P-MMD) and first-frame LPIPS against the start image. Bold: best generated source (none where no operating-room difference is clear); P-MMD scales differ between domains. $^*$Scored with padding bars. --: no clips, not built from our starts, or stills.}
\label{tab:quality}
\small
\setlength{\tabcolsep}{5pt}
\renewcommand{\arraystretch}{0.92}
\begin{tabular}{@{}lcccccccccc@{}}
\toprule
 & \multicolumn{5}{c}{Falls} & \multicolumn{5}{c}{Operating room} \\
\cmidrule(lr){2-6}\cmidrule(lr){7-11}
Source & P-MMD$\downarrow$ & FVD$\downarrow$ & DOVER$\uparrow$ & LPIPS$\downarrow$ & Dyn. & P-MMD$\downarrow$ & FVD$\downarrow$ & DOVER$\uparrow$ & LPIPS$\downarrow$ & Dyn. \\
\midrule
GenHSI-style & 37.3 & 1625 & 0.558 & 0.048 & 0.641 & 3.77 & 933 & 0.345 & \textbf{0.044} & 0.133 \\
OF-Syn & \textbf{21.7} & \textbf{1381} & \textbf{0.676} & -- & 0.611 & -- & -- & -- & -- & -- \\
Direct diffusion & 41.4 & 1649 & 0.564 & \textbf{0.046} & 0.697 & 4.02 & 939 & \textbf{0.387} & 0.049 & 0.133 \\
VIGA & 72.2 & 2102 & 0.554 & 0.616 & 0.560 & -- & -- & -- & 0.714 & -- \\
\midrule
\method, fixed rules & 48.2 & 1585 & 0.557 & 0.114 & 0.090 & 4.79 & 985 & 0.294 & 0.173 & 0.053 \\
\method, agent & 43.0 & 1696 & 0.551 & 0.079 & 0.504$^*$ & 3.31 & 955 & 0.319 & 0.046 & 0.017 \\
\bottomrule
\end{tabular}
\end{table*}

\paragraph{Labels and scoring.} In the main comparison each source trains with the labels it ships: from its own event time onward if it states one (push against pat: within its event span), otherwise on the clip's class for every frame or window (\emph{whole-clip} labels); note that in falls a whole-clip source thus gives no training windows labelled walking or fallen. OF-Syn ships hand-labelled event times, fixed rules hand-set ones and our agent those of its check, whereas the other sources ship none, except GenHSI-style's end frame in the operating room. We give differences, taken before rounding, with 95\% bootstrap intervals, over sessions of recordings in the operating room and groups of people in push against pat, with the best external baseline picked anew in each draw, and call one \emph{clear} when its interval excludes zero. Each source's training length is chosen on its own held-out clips against its own labels, in folds that never split an event from its look-alike, and no test video chooses anything. Against 3,000 steps for every source, this rule changed no AUROC verdict against the external baselines in \cref{tab:results} (details: supplement).

\subsection{Results}\label{sec:results}

Our agent's clips train the best detectors of any generated source on real held-out video (\cref{tab:results}), break the constraint of their sentence less often overall than direct diffusion's and GenHSI-style's clips (\cref{tab:labelsrc}), and are on par with the external baselines in fine-grained visual quality, though behind them in global quality in the operating room (\cref{tab:quality}).

\paragraph{Our clips train the best detectors.} Trained on our agent's clips alone, a detector reaches the highest AUROC of any generated source on all five tests (\cref{tab:results}), which supports the use of such clips for the downstream training of detectors. The lead over the external baselines is clear on both falls tests ($\dagger$) and within noise in the operating room and in push against pat, and over our own fixed rules it is clear indoors and against near misses ($\ddagger$). In balanced accuracy ours is the highest on four tests and level with OF-Syn in the wild. Real fall videos still train a detector with a clearly better AUROC in the wild, though not indoors, and a higher balanced accuracy on both falls tests, whereas in push against pat our clips are within noise of real ones.

\paragraph{The lead on falls comes largely from the label.} The check times the event in every clip our agent ships (\cref{fig:qualcomp}), whereas a prompted clip carries only its class. On the same agent clips, these times clearly raise AUROC over whole-clip labels on both falls tests, and clearly more than a shared 2D pose onset does (supplement). Once every source is timed by a shared rule, other generators' clips train about as well as ours, so we argue that the 3D check contributes the label rather than better pixels: an event time for every shipped clip, with no person labelling it and no hand-written rule per domain. In push against pat times cannot act, since nearly all event spans are shorter than the detector's window.

\paragraph{The operating room is the most challenging setting.} Real OR recordings carry no sterility-breach labels, so no real-data detector could be trained for comparison. This is precisely the gap that synthetic events are meant to fill. The evaluation is necessarily small, and every detector performs closer to chance here than on falls, reflecting the subtlety of the event. The agent's detector achieves the highest AUROC both on all frames and on near misses, although its margin over the strongest external baseline is within noise (\cref{tab:results}). It clearly outperforms fixed rules ($\ddagger$) and direct diffusion on near misses, the cases that most require an accurate event label.

\paragraph{The same framework generalizes beyond safety-critical events.} In push against pat the agent's detector again has the highest AUROC of the generated sources, within noise of direct diffusion, on a test that motion alone largely solves, since an untrained frame difference already reaches 0.891. With a third of the clips per source the order in balanced accuracy reverses, and the detector separates a push from a pat rather than from every contact (supplement).

\begin{table}[t]
\centering
% caption shortened to CVPR norm (Raahim #285); long version in ~/.cache/papersesh/captions-1110/bak/
\caption{\textbf{Does the clip show its label?} Check: Claude Opus~5.5, which drives the agent. \emph{Miss/look}: \% of events missed, look-alikes called events. \emph{CG}: called computer graphics (pooled). \emph{Right}: OR sentence picked by two authors, source hidden (--: not marked). $^*$Falls only. Bold: best or tied.}
\label{tab:labelsrc}
\footnotesize
\setlength{\tabcolsep}{2.5pt}
\renewcommand{\arraystretch}{0.92}
\begin{tabular*}{\columnwidth}{@{\extracolsep{\fill}}lccccc@{}}
\toprule
 & \multicolumn{3}{c}{Miss/look\,\%$\downarrow$} & & \\
\cmidrule(lr){2-4}
Source & Falls & OR & Push & CG\,\%$\downarrow$ & Right$\uparrow$ \\
\midrule
OF-Syn$^*$ & 16/\textbf{0} & n/a & n/a & \textbf{0} & -- \\
Direct diffusion & 20/16 & \textbf{16}/24 & 16/\textbf{0} & \textbf{0} & 0/10 \\
VIGA & \textbf{4}/28 & 36/\textbf{0} & \textbf{8}/\textbf{0} & 100 & -- \\
GenHSI-style & 20/52 & 48/12 & 96/\textbf{0} & 9 & -- \\
\midrule

\method, agent & 8/12 & \textbf{16}/8 & \textbf{8}/\textbf{0} & 3 & \textbf{9/10} \\
\bottomrule
\end{tabular*}
\end{table}

\paragraph{Our clips break their input prompt less often.} On a check by Claude Opus~5.5 of 25 clips of each kind per domain, whose questions passed a test on clips with planted faults (supplement), our agent's clips miss the event or show it in a look-alike no more often than those of direct diffusion and GenHSI-style on every count, and mostly less often (\cref{tab:labelsrc}); OF-Syn and VIGA each have the lowest rate on at least one count. Marks by two authors point the same way: blind to the label, they agree with the agent on 13 of 14 random fall clips, and in the operating room, with the method hidden and each clip's sentence shown, on 19 of 20. Asked to pick each clip's sentence, source hidden, both were right on 9/10 of the agent's operating-room clips and 0/10 of direct diffusion's, although one author, shown no sentence, found direct diffusion to match its sentence about as often on falls. None of the agent's 6 clips per domain marked blind on falls and in the operating room shows a visible fault (supplement), whereas some of direct diffusion's and all of GenHSI-style's do.

\paragraph{Fine-grained quality is on par with the baselines.} We measure clip quality at two levels, since a clip may look right as a whole and still be wrong in its fine detail.

For \emph{Macro} measures, we score a clip, or a set of clips, as a whole. FVD~\citep{unterthiner2018fvd} fits Gaussians $\mathcal{N}(\mu_r,\Sigma_r)$ and $\mathcal{N}(\mu_g,\Sigma_g)$ to I3D video features of real and generated clips and reports their Fr\'echet distance, $\|\mu_r-\mu_g\|_2^2+\operatorname{Tr}\bigl(\Sigma_r+\Sigma_g-2(\Sigma_r\Sigma_g)^{1/2}\bigr)$; lower is better. DOVER~\citep{wu2023dover} is a learned no-reference quality score in $[0,1]$ that fuses a technical branch (blur, noise, compression artefacts) with an aesthetic branch (composition, content), so it needs no real counterpart. The dynamic degree of VBench~\citep{huang2024vbench} estimates optical flow between consecutive frames with RAFT. It marks a clip as dynamic when its largest flow magnitudes exceed a resolution-dependent threshold, and reports the share of dynamic clips. This guards against clips that score well simply by not moving.

For \emph{Micro} measures, we compare local patches and target fine-grained detail, such as hands and faces, that a global score can average away. Patch-MMD is the squared maximum mean discrepancy between the sets $A$ and $B$ of DINOv3~\citep{simeoni2025dinov3} patch embeddings from generated and real frames, $\mathbb{E}[k(a,a')]+\mathbb{E}[k(b,b')]-2\,\mathbb{E}[k(a,b)]$ with a Gaussian kernel $k$ and $a,a'\in A$, $b,b'\in B$, reported $\times$1,000; it is zero when the two patch distributions coincide. First-frame LPIPS~\citep{zhang2018lpips} is the perceptual distance between the generated first frame and the start image. It is computed as a channel-weighted $\ell_2$ distance between normalised deep features, averaged over spatial positions and summed over layers, and measures how faithfully local detail is preserved.

At the micro level, our agent's clips are on par with the external baselines in both domains, with the lowest patch-MMD in the operating room (\cref{tab:quality}). At the macro level, they are close to the baselines on falls but behind them in the operating room, where they move least.

\paragraph{Limitations.}
Our agent currently relies on a closed model, which limits reproducibility; an open-model variant is a natural next step. In exchange, every clip comes with a measured label and event time. Each clip uses a single start frame and a fixed camera. The agent authors and refines its own event check, which would benefit from an independent audit. Its operating-room geometry agrees with MM-OR's Kinect depth to a median of 0.44\,m, improving to 0.13\,m after rescaling. Stored fall-check outputs are reproduced in 93 of 98 re-runs. Not all checks could be re-run, however, including those for the operating room, and for some flagged fall clips the first version of the check disagrees on the shipped clip. Our label validation is small and author-annotated and so our realism claim therefore rests on the absence of visible faults in a small-scale blind study rather than on leading every appearance metric.

\section{Conclusion}
\label{sec:conclusion}
In this paper, we introduce an agentic vision-as-inverse-graphics pipeline with verifiable feedback for rare event generation. Our pipeline converts a start frame into a metric 3D scene, writes the code that measures the event and edits motion until an event clip and a look-alike both pass physical constraints leveraging outputs from physics' simulators and code environments, so every generated clip carries a label and event time measured in 3D. We demonstrate the utility of our framework across three different domains comprising human falls, sterility breach detection in the OR and push/pat events. The generated videos match state-of-the-art baselines on both macro and micro metrics of global and local video and image quality. They also violate physical constraints less often than the baselines. Moreover, detectors trained only on our our generated clips match or exceed those trained on real or other baseline generated data when evaluated on held-out real videos, confirming the clips' value for downstream training of machine learning models. Future work includes improving our pipeline by incorporating multi-view output, rendering an event  panoptically through several cameras and multi-view input so that the scene can built from several calibrated views that bypass occlusions and obstructions in general real-world settings.
{
    \small
    \bibliographystyle{ieeenat_fullname}
    \bibliography{main}
}


\end{document}